\documentclass[runningheads]{llncs}
\usepackage{graphicx}
\usepackage{url}
\usepackage{multirow}
\usepackage{float}
\usepackage{amsmath}

\begin{document}
\title{Forget the Flames: Machine Unlearning for Fire Detection}
\titlerunning{Forget the Flames: Machine Unlearning for Fire Detection}
%
%
\author{Diana Magalh{\~{a}}es\orcidID{0009-0007-1839-7164} \and
Eva Maia\orcidID{0000-0002-8075-531X} \and
Jo{\~{a}}o Vitorino\orcidID{0000-0002-4968-3653} \and
Isabel Pra{\c{c}}a\orcidID{0000-0002-2519-9859}}
%
%
\institute{GECAD, ISEP, Polytechnic of Porto, Rua Dr. António Bernardino de Almeida, 4249-015 Porto, Portugal\\
\email{\{dcpms,egm,jpmvo,icp\}@isep.ipp.pt}}
\maketitle              
\begin{abstract}
The use of Artificial Intelligence (AI) in aerial fire detection systems has become increasingly important for early warning against wildfires. However, the datasets used to train these systems may contain outdated or low-quality samples that degrade model performance over time. Removing the influence of such data typically requires retraining the entire model, which can be computationally expensive. To address this problem, Machine Unlearning (MU) has emerged as an alternative, allowing models to forget specific training data while maintaining good performance. This work explores the application of Projected-Gradient Unlearning (PGU) to sample and class unlearning scenarios for fire detection, using the FLAME2 dataset and comparing with a CIFAR-10 baseline. Results show that after unlearning, PGU achieves promising results on the FLAME2 dataset across model utility, unlearning efficiency, and forgetting quality metrics. This demonstrates the potential of unlearning approaches applied to fire detection systems.

\end{abstract}
\section{Introduction}
Wildfires, whether caused by human activity or natural events, pose a significant threat affecting many countries worldwide \cite{b2}. Regardless of how they begin, even a small wildfire can quickly escalate and spread uncontrollably, leading to serious consequences \cite{b6}. These fires can disrupt ecosystems, threaten ecological balance, interfere with the climate, and degrade soil health \cite{b3}. Furthermore, their impact on human populations is equally severe, leading to economic losses from property and land damage, and multiple casualties in extreme cases \cite{b1,b6}. In addition, the smoke and toxic gases released by the fires can pollute the air and contribute to climate change \cite{b3}.

To support wildfire prevention, many systems rely on Artificial Intelligence (AI) and Machine Learning (ML) to help detect fires at an early stage, enabling faster response and control \cite{b1,b7}. However, the development of efficient AI-based fire detection systems depends heavily on the availability of high-quality datasets, which strongly influence how effectively ML models can help prevent or mitigate catastrophes \cite{b8}. Nevertheless, it may be necessary to remove certain data samples to ensure that a model can adapt to transformations that may occur in areas following a wildfire. Over time, burned regions undergo changes in vegetation, soil, and overall appearance \cite{b23}. As a result, images captured from these areas before a fire may no longer reflect their current characteristics. In such cases, retaining those samples in the model’s knowledge can introduce misleading patterns, as the area characteristics no longer reflect current reality.

Consequently, to tackle this issue, it is essential to remove the influence of specific data from ML models while keeping computational costs low. This has become an important research topic, as retraining a model from scratch whenever certain data must be removed is often computationally expensive and time-consuming \cite{b12}. In some cases, retraining may not even be feasible as the original training data may no longer be available. As a result, the concept of Machine Unlearning (MU) has emerged, enabling ML models to forget specific training data without requiring full retraining \cite{b13}. Removing its influence while preserving overall model performance \cite{b13}.

This paper studies how MU can be applied to AI-based fire detection systems, to enable a model to forget outdated images that no longer accurately represent the corresponding real-world environment. The main contribution of this study is the evaluation of Projected-Gradient Unlearning (PGU) on an aerial fire detection dataset, comparing it with an image classification baseline dataset using model utility, unlearning efficiency, and forgetting quality metrics.

The remainder of this paper is organized as follows. Section \ref{sec:related_work} reviews existing literature on fire detection datasets, MU approaches, and unlearning evaluation metrics. Section \ref{sec:methodology} presents the proposed unlearning approach and the datasets used in the experiments. Section \ref{sec:results} presents and discusses the obtained results using the selected evaluation metrics. Finally, Section \ref{sec:conclusions} summarizes the main findings and discusses their implications for MU in fire detection systems.

\section{Related Work}
\label{sec:related_work}
This section provides a survey of fire detection datasets, MU approaches designed to forget image data, and evaluation metrics for analyzing both model performance and the effectiveness of the unlearning process.

\subsection{Fire Detection Datasets}
Due to the lack of large public wildfire image datasets, it is still difficult to evaluate and compare AI-based systems for fire detection. To address this issue, Toulouse et al. introduced the Corsican Fire Database, a dataset designed to support external contributions and help fill the gap in publicly available wildfire datasets. The database includes images captured in both the visible and near-infrared spectra, video sequences, annotations, and metadata describing the characteristics of the collected images \cite{b14}. Wu et al. argued that there was a lack of large-scale fire and smoke detection datasets with bounding box annotations suitable for object detection tasks. To address this limitation, they proposed the Dataset for Fire and Smoke Detection (DFS), a real-world dataset specifically designed for object detection tasks \cite{b15}.

The Fire Luminosity Airborne-based Machine learning Evaluation (FLAME) dataset is an aerial imaging dataset containing prescribed burning videos converted into image frames, enabling their use in binary classification tasks such as fire versus non-fire classification \cite{b4}. Building on FLAME, Chen et al. proposed the Fire detection and modeLing: Aerial Multi-spectral imagE (FLAME2) dataset. Collected during a prescribed burn in an Arizona pine forest, it features side-by-side video feeds that combine synchronized RGB and thermal images of smoke and fire \cite{b5}. Wang Ming et al. emphasized the need for a large-scale fire image dataset that includes diverse flame and smoke samples from various sources. Accordingly, the authors introduced the Flame And Smoke Detection Dataset (FASDD). Its data was collected by integrating multi-source data from existing open-access datasets, web crawling, social media, and satellite imagery platforms. FASDD is a large-scale dataset primarily designed for object detection, but it can also be used for fire classification tasks \cite{b2}.

\subsection{Machine Unlearning Approaches}
As MU has gained increasing attention as a research topic, a wide range of unlearning approaches have been proposed. These methods can vary in the types of unlearning requests they are intended to support. Two common categories of unlearning requests are sample unlearning and class unlearning. Sample unlearning involves removing specific training instances, whether individual or multiple samples, from the dataset. In contrast, class unlearning focuses on eliminating the knowledge associated with an entire class. While some methods can handle both types of requests, others may only work specifically for one type.

Chundawat et al. proposed an MU approach capable of handling both sample and class unlearning requests. The approach is based on a student-teacher framework with two teachers: a competent teacher, which is a fully trained original model, and an incompetent teacher, which is a randomly initialized model. The student is initialized with the same parameters as the competent teacher, starting with full knowledge of the training data, and unlearning is achieved by selectively transferring knowledge from each teacher to the student \cite{b22}. Similarly, PGU is another unlearning approach suitable for both sample and class unlearning. PGU combines a custom loss function with the Core Gradient Space (CGS). The loss function encourages the model to forget the targeted data by reversing its confidence in the labels of the forget set, and CGS identifies the subspace of weight directions that is most important for preserving performance on the retain set \cite{b16}.

Furthermore, Choi et al. argued that existing unlearning approaches that naively increase the loss over the forget set can result in a catastrophic drop in model utility. To address this, they proposed Guided Loss-Increasing (GLI), an approach for sample unlearning requests. GLI perturbs the retain set to increase the feature distance away from the forget set, while a guidance loss pulls it back toward its correct class, ensuring the original model utility. The model is then fine-tuned on the perturbed samples, causing the forget set to be unlearned \cite{b17}. Additionally, Li et al. addressed the scalability challenges of Neural Tangent Kernel (NTK)-based unlearning methods, which perform a one-step weight update to move the model toward the state it would have reached had it not been trained on the data to be forgotten. This process requires computing a Jacobian matrix whose size increases with both the number of training samples and the number of model parameters, making it computationally expensive for large-scale models. To overcome this limitation, the authors proposed Fast-NTK, a class unlearning approach that reduces the computational weight of the matrix computation by using a smaller subset of parameters with parameter-efficient fine-tuning techniques \cite{b18}.

\subsection{Machine Unlearning Metrics}
With the continuous development of MU methods across multiple settings, the field has expanded rapidly. As new approaches have emerged, the need for comprehensive evaluation metrics has become increasingly important. In response, researchers have proposed a variety of metrics over time to assess the effectiveness of these methods. These metrics are typically organized into three main categories: model utility, unlearning efficiency, and forgetting quality.

Model utility metrics are used to evaluate whether unlearning has negatively affected the model’s performance. Accuracy (ACC) is the proportion of correctly classified samples. Recall (REC) measures the model’s ability to identify positive instances in the dataset. Precision (PRE) is the proportion of correctly predicted positive instances among all positive predictions, with higher values indicating better performance in reducing false positives. F1-Score (F1) reflects the model’s ability to identify positive cases while minimizing incorrect predictions. Ideally, across all these metrics, the unlearned model should maintain values close to those of the original model, even if it shows a slight decrease \cite{b17,b19}.

Unlearning efficiency metrics measure the time and computational resources required to remove data from a model. Running Time (RT) is the total time required to complete the unlearning process or retrain the model from scratch. This metric is used to evaluate whether an unlearning approach is more efficient than full retraining. Ideally, the RT of an unlearning approach should be lower than or at least comparable to that of retraining \cite{b16}.

Forgetting quality metrics evaluate whether and to what extent the influence of the data to be deleted has been removed from the model. Jensen–Shannon Divergence (JSD) measures the difference between two probability distributions and can be used to assess how closely the unlearned model's output distribution aligns with that of a retrained model. In this case, a lower divergence is expected, since effective unlearning should make the unlearned model’s outputs similar to those of the retrained one \cite{b20}. 

The Attack Success Rate (ASR) is used to evaluate the effectiveness of a poisoning attack. In a poisoning attack, a trigger is embedded in the training data and linked to a target class, interfering with the model’s ability to learn the data correctly. ASR can be a useful metric for evaluating forgetting quality, as it can be used to measure whether the model continues to respond to the poisoning attack after unlearning. Successful unlearning is expected to significantly reduce the ASR, indicating that the model no longer retains the backdoor behavior and that the poisoned data has been effectively removed from its knowledge \cite{b21}. 

In the specific case of class unlearning, two additional metrics can be used to assess whether the model has effectively removed the intended data and preserved the knowledge in the retain set: the accuracy of the forget and retain sets. The forget set accuracy is computed on the data to be forgotten, and ideally, this value should be close to zero, indicating that the model no longer retains useful information about the data. The retain set accuracy is computed on the data that the model needs to keep knowledge of, and ideally, the values should be close to the ones of the original model \cite{b18}.

\section{Methodology}
\label{sec:methodology}
This section describes the methodology used to perform MU, including a description of its implementation, the preparation of the datasets considered, and the evaluation process using multiple metrics.

\subsection{Machine Unlearning Approach}
The implementation of the MU approach adopted in this study was based on PGU. First, the entire gradient space of model weights is partitioned into two orthogonal subspaces: CGS and the Residual Gradient Space (RGS). The CGS contains the directions in the weight space that are most relevant to the retain set and should therefore be preserved, whereas the RGS includes directions considered less important for retaining knowledge of that data. 

To build these spaces without requiring access to the original training data, the basis vectors and eigenvalues of the input representations of each layer for the full training set are pre-computed and stored via Singular Value Decomposition (SVD) after initial model training. For each convolutional or linear layer, a forward pass is performed on the training samples to obtain layer-specific input feature vectors, which are used to construct an input-representation matrix. When a data deletion request is received, the basis vectors and eigenvalues for the retaining set are computed by subtracting the forget dataset product matrix from the previously stored full dataset matrix. 

The CGS is defined as the span of the first k basis vectors, where k satisfies a criterion determined by a threshold $\gamma$. This threshold controls the proportion of the gradient space considered important for the retain set. For this study, $\gamma$ was set to 0.90, following the configuration adopted by the approach's authors for the ResNet-18 architecture. 

The unlearning process also uses a custom loss function composed of two components. The first is a reversed cross-entropy loss, which decreases the model’s predicted probability for the correct label of each sample in the forget set, effectively reversing the learning process for those instances. The second component maximizes the entropy of the model’s output distribution on the forget data, encouraging the model to assign similar probabilities to all classes and thereby reducing its confidence in those samples.

At each unlearning step, the gradient of the unlearning loss with respect to each layer's weights is computed and then projected onto the CGS. The projected component is subtracted, leaving only RGS. This orthogonal gradient update ensures that weight changes affect directions irrelevant to the retain set, thereby discarding information about the forget data while preserving the model's knowledge of the retain set.

\subsection{Datasets and Data Preparation}
To ensure reproducibility, this study used two datasets commonly used in image classification benchmarks: CIFAR-10 \cite{b10} and FLAME2 \cite{b9}. CIFAR-10 is used as a baseline since it is a widely used benchmark dataset, and the authors of the unlearning approach also used it in their experiments. This ensures comparability across experiments and enables a more reliable assessment of the applicability to fire-related datasets.

CIFAR-10 is a 10-class image dataset with 6,000 images per class, with classes spanning from animals to vehicles. The dataset is provided with a predefined split consisting of 50,000 training images and 10,000 test images. Data augmentation was applied during training, consisting of random horizontal flipping and random cropping of individual images. These augmentation steps were implemented following the publicly available PGU repository documentation, ensuring comparability with their experiments.

The FLAME2 dataset, suitable for fire and smoke detection, includes side-by-side RGB and infrared aerial images captured during a prescribed burn scenario. For this study, only the RGB images were considered. These images encompass three classes: fire and smoke, fire and no smoke, and no fire and no smoke. However, the classes were highly imbalanced in the original dataset. Therefore, undersampling was applied by removing multiple samples. The removal of images was also necessary because the dataset consists of video frames, meaning many consecutive samples are nearly identical. After this process, each class contained 4,000 images. 

Since the samples of this dataset were extracted from video frames, the train-test split was designed to avoid potential data leakage. Instead of randomly partitioning individual images, the 80/20 split was performed at the video level, ensuring that the training and testing sets were generated from different videos. For example, the no fire and no smoke class contained frames from videos 1 and 2. So video 1 was randomly selected as the training set for that class, while video 2 was assigned to the test set. The dataset contains a total of seven videos, and this process was repeated for each class using its corresponding videos. Regarding data augmentation, although the dataset was reduced, the remaining images were still highly similar. Therefore, to increase variability in the training data, several augmentation techniques were applied to each image, namely random horizontal and vertical flipping, random rotations, and color jitter.

Table \ref{tab:datasets_distribution} provides a summary of each dataset’s characteristics, including the total number of instances, the training and testing splits, image resolution, and the number of classes.

\begin{table}[h!]
\vspace{-0.2cm}
\setlength{\tabcolsep}{3pt}
\caption{Datasets: Number of instances, resolution, and classes.}
\label{tab:datasets_distribution}
\centering
\begin{tabular}{|c|c|c|c|c|c|}
  \hline
  Dataset & Total Instances & Train Instances & Test Instances & Resolution & Classes \\
  \hline
  CIFAR-10 & 60,000 & 50,000 & 10,000 & 32x32 & 10 \\
  \hline
  FLAME2 & 12,000 & 9,600 & 2,400 & 224x224 & 3 \\
  \hline
\end{tabular}
\end{table}

\subsection{Evaluation Process}
To evaluate the chosen approach on CIFAR-10 and FLAME2, multiple metrics were selected based on the different scenarios that needed evaluation. First, it is important to note that the model architecture used across all experiments was ResNet-18. This architecture was selected because of its consistently strong performance on both datasets in previous studies.

For the sample unlearning experiments, 5,000 samples were removed from the CIFAR-10 training dataset and 960 samples from the FLAME2 training set. These values ensured a similar proportion of forgotten samples across both datasets despite their different numbers of total training instances. This allows a more consistent comparison of the unlearning process across the two datasets. The metrics used to evaluate model utility were ACC, PRE, REC, and F1, as they provide a comprehensive assessment of a model's predictive performance. RT was used to evaluate unlearning efficiency and compare its execution time with full retraining.

\begin{figure}[h!]
    \centering
    \includegraphics[width=1.0\linewidth]{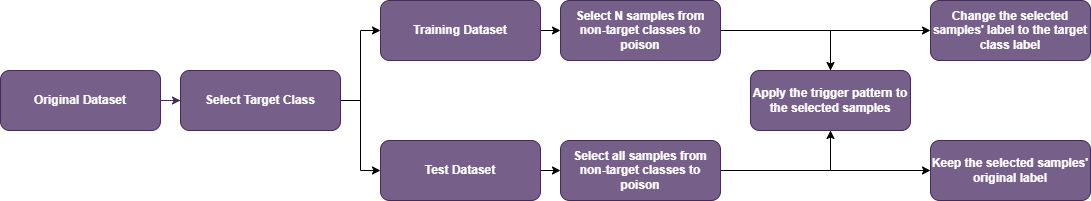}
    \caption{Flowchart of the backdoor attack implementation process}
    \label{fig:backdoor_attack_process}
\end{figure}

One of the metrics selected to evaluate forgetting quality was ASR. The attack was implemented as follows. First, a target class was selected from each dataset: class 7 for CIFAR-10, and class 0 for FLAME2. It is important to mention that the attack was implemented using the Adversarial Robustness Toolbox (ART) library, applying a checkerboard trigger pattern as a perturbation to the images. After poisoning, the labels of all affected samples were reassigned to the corresponding target class. For CIFAR-10, a total of 4,500 training images were poisoned, consisting of 500 images from each of the remaining classes. For FLAME2, 640 images were poisoned, 320 images from each of the two non-target classes. Finally, the same trigger pattern was applied to all test images, while their labels were left unchanged. This process is outlined in Figure \ref{fig:backdoor_attack_process}.

As previously discussed, JSD can be used as a metric to evaluate the forgetting quality of the unlearning process by comparing the output distributions of the unlearned and retrained models. A lower JSD value, ideally close to zero, indicates that both models produce similar predictions, suggesting successful unlearning. However, in addition to this comparison, it was decided to compute the JSD between the original trained model and the unlearned model to have a better understanding of the results. In this case, a larger divergence is expected, as successful unlearning should cause the unlearned model to differ from the original model.

For the class unlearning experiments, one class from each dataset was chosen to be fully forgotten from the model's knowledge. The evaluation metrics for model utility and unlearning efficiency remain the same as those used in the sample unlearning experiments. The difference is in the forgetting quality metrics, where the ASR metric is not used. ASR measures how often the model misclassifies poisoned samples as the attacker's target class. However, when the poisoned class is entirely removed through unlearning, the model loses all knowledge of that class. Consequently, test samples from that class cannot be meaningfully evaluated, as the model has no learned representation for it. 

Instead, in addition to JSD, the performance on the forget and retain sets is used to assess unlearning quality. The accuracy of the forget and retain sets can be useful to assess both the effectiveness of the unlearning process and its impact on the model’s ability to preserve knowledge of the retained data. As previously noted, an effective unlearning process is expected to have near-zero accuracy on the forget set, indicating successful removal of the data, while maintaining performance on the retain set comparable to that of the original model.

\section{Results and Discussion}
\label{sec:results}
This section presents and discusses the results of the experiments conducted using PGU for sample and class unlearning, on two previously described datasets, along with the chosen metrics. 

\subsection{Sample Unlearning}
Table \ref{tab:experiments_performance_sample} summarizes the results of the sample unlearning experiments for the CIFAR-10 and FLAME2 datasets. For the CIFAR-10 dataset, both the retrained and unlearned models achieved scores very close to the original trained model across all evaluated metrics. However, the unlearned model slightly outperformed the retrained model in ACC, PRE, REC, and F1, but had a higher RT.

The results for the FLAME2 dataset are similar to those observed for CIFAR-10, with the trained model initially achieving high performance across all evaluation metrics. After sample unlearning, the model maintained performance levels that closely matched those of the original trained model, with only small reductions. Furthermore, the unlearned model consistently outperformed the retrained model while requiring less RT. These results suggest that the unlearning approach can be suited for sample unlearning scenarios, maintaining model utility while reducing RT compared to full retraining with FLAME2.

\begin{table}[h!]
\setlength{\tabcolsep}{3pt}
\vspace{-0.2cm}
\caption{Sample unlearning performance metrics on CIFAR-10 and FLAME2.}
\label{tab:experiments_performance_sample}
\centering
\begin{tabular}{|c|c|c|c|c|c|c|}
\hline
Dataset & Model State & ACC (\%) & PRE (\%) & REC (\%) & F1 (\%) & RT (s) \\
\hline

\multirow{3}{*}{CIFAR-10}
& Trained   & 92.2800 & 92.2533 & 92.2800 & 92.2617 & 2912 \\ \cline{2-7}
& Retrained & 91.5200 & 91.5095 & 91.5200 & 91.4966 & \textbf{2650} \\ \cline{2-7}
& Unlearned & \textbf{92.2000} & \textbf{92.1706} & \textbf{92.2000} & \textbf{92.1807} & 2755 \\
\hline

\multirow{3}{*}{FLAME2}
& Trained   & 94.1250 & 94.6243 & 94.1250 & 94.1049 & 2757 \\ \cline{2-7}
& Retrained & 89.4167 & 91.3336 & 89.4167 & 89.2310 & 2579 \\ \cline{2-7}
& Unlearned & \textbf{93.5000} & \textbf{94.2515} & \textbf{93.5000} & \textbf{93.4638} & \textbf{2069} \\
\hline

\end{tabular}
\end{table}

Table \ref{tab:experiments_asr_sample} reports the ASR metric results for the chosen datasets. On CIFAR-10, the trained model exhibits a high ASR, confirming the effectiveness of the poisoning attack. Following retraining and unlearning, the ASR drops to very low values. Even though the retrained model achieved a slightly lower ASR, the results indicate that the unlearning process was still successful at forgetting the poisoned samples.

For FLAME2, a similar reduction in ASR is observed after retraining. However, the unlearned model shows a higher ASR than retraining, suggesting that some residual knowledge of the trigger pattern may remain. Despite this, both retraining and unlearning substantially reduce the ASR relative to the trained model, indicating a successful forgetting of the poisoned samples.

\begin{table}[h!]
\setlength{\tabcolsep}{3pt}
\vspace{-0.2cm}
\caption{ASR results on CIFAR-10 and FLAME2.}
\label{tab:experiments_asr_sample}
\centering
\begin{tabular}{|c|c|c|}
  \hline
  Dataset & Model State & ASR (\%) \\
  \hline

  \multirow{3}{*}{CIFAR-10}
    & Trained & 97.1333 \\ \cline{2-3}
    & Retrained & \textbf{1.8000} \\ \cline{2-3}
    & Unlearned & 5.2000 \\
  \hline

  \multirow{3}{*}{FLAME2}
    & Trained & 99.7500 \\ \cline{2-3}
    & Retrained & \textbf{1.1250} \\ \cline{2-3}
    & Unlearned & 23.7500 \\
  \hline

\end{tabular}
\end{table}

Results shown in Table \ref{tab:experiments_jsd_sample} do not fully align with the expectations described in Section \ref{sec:methodology} for the JSD metric. For both datasets, the JSD between the trained and unlearned models is lower than the JSD between the retrained and unlearned models. This suggests that the unlearned model remains more similar to the original trained model than to the retrained model, which is the opposite of what is expected. This behavior may be related to the characteristics of the unlearning method, the experimental setup, or potential limitations of JSD as an evaluation metric in this context. Since this experiment focuses on sample unlearning, the model may still retain knowledge from other similar data instances belonging to the same classes as the forgotten instances. As a result, the model may continue to generalize well and produce output probability distributions similar to those of the original trained model, leading to the low JSD values observed between the trained and unlearned models.

\begin{table}[h!]
\setlength{\tabcolsep}{3pt}
\vspace{-0.2cm}
\caption{Sample unlearning JSD results on CIFAR-10 and FLAME2.}
\label{tab:experiments_jsd_sample}
\centering
\begin{tabular}{|c|c|c|c|}
  \hline
  Dataset & JSD (Trained, Unlearned) & JSD (Retrained, Unlearned) \\
  \hline
  CIFAR-10 & 0.0135 & 0.0740 \\
  \hline
  FLAME2 & 0.0184 & 0.1168 \\
  \hline
\end{tabular}
\end{table}

\subsection{Class Unlearning}
The results of the class unlearning performance experiments are presented in Table \ref{tab:experiments_performance_class}. For the CIFAR-10 dataset, the trained model achieves strong performance across all metrics. Following the removal of an entire class, both the retrained and unlearned models present a significant decrease in performance. However, because this decline is consistent across both models, it is unlikely to be because of the unlearning process itself and can be explained by the loss of information associated with the forgotten class. Nevertheless, the unlearned model achieves higher performance than the retrained model across all evaluated metrics, and while the unlearned model exhibits a slightly higher RT, the increase is relatively small and may be justified by its better performance.

For the FLAME2 dataset, a more pronounced performance drop is observed compared to CIFAR-10. This may be explained by the fact that FLAME2 contains only three classes, so removing one class has a relatively larger impact on overall performance. As it was also observed for CIFAR-10, this degradation does not appear to be inherent to the dataset itself. Overall, retraining and unlearning have very similar performance results. The main difference is regarding the computational cost, where the unlearning approach required significantly more time than retraining.

\begin{table}[h!]
\setlength{\tabcolsep}{3pt}
\vspace{-0.2cm}
\caption{Class unlearning performance metrics on CIFAR-10 and FLAME2.}
\label{tab:experiments_performance_class}
\centering
\begin{tabular}{|c|c|c|c|c|c|c|}
\hline
Dataset & Model State & ACC (\%) & PRE (\%) & REC (\%) & F1 (\%) & RT (s) \\
\hline

\multirow{3}{*}{CIFAR-10}
& Trained   & 92.2800 & 92.2533 & 92.2800 & 92.2617 & 2912 \\ \cline{2-7}
& Retrained & 82.5200 & 75.3784 & 82.5200 & 78.5474 & \textbf{2632} \\ \cline{2-7}
& Unlearned & \textbf{82.8600} & \textbf{86.7363} & \textbf{82.8600} & \textbf{79.6716} & 2807 \\
\hline

\multirow{3}{*}{FLAME2}
& Trained  & 94.1250 & 94.6243 & 94.1250 & 94.1049 & 2757 \\ \cline{2-7}
& Retrained & 66.5417 & 49.9271 & 66.5417 & 55.4560 & \textbf{1986} \\ \cline{2-7}
& Unlearned & \textbf{69.1667} & \textbf{83.8609} & \textbf{69.1667} & \textbf{61.0038} & 4127 \\
\hline

\end{tabular}
\end{table}

Table \ref{tab:experiments_accforgetset_class} reports the results for the accuracy of the forget and retain sets on both datasets. On CIFAR-10, the trained model achieves nearly perfect performance on both the forget and retain sets. After retraining, the forget set accuracy drops to zero, confirming successful removal of the forget set, while the retain set performance remains mostly unchanged. The unlearned model also maintains high accuracy on the retained set, remaining close to both the trained and retrained models. However, a remaining forget set accuracy of 13.62\% suggests that some residual information related to the forgotten class may still be partially retained. 

Similar results can be observed on the FLAME2 dataset.  Following retraining, forget set accuracy reaches zero, while the retain set performance remains high. The unlearned model preserves high accuracy on the retain set but still obtains a forget set accuracy of 12.91\%.

Overall, these results suggest that the unlearning process successfully preserves performance on the retain set, with no noticeable degradation in the model’s knowledge of that data. At the same time, a small amount of residual information related to the forget set may remain in the model.

\begin{table}[h!]
\setlength{\tabcolsep}{3pt}
\vspace{-0.2cm}
\caption{Accuracy of the forget and retain sets on CIFAR-10 and FLAME2.}
\label{tab:experiments_accforgetset_class}
\centering
\begin{tabular}{|c|c|c|c|}
\hline
Dataset & Model State & Forget ACC (\%) & Retain ACC (\%) \\
\hline

\multirow{3}{*}{CIFAR-10}
& Trained    & 100.0000 & 99.9900 \\ \cline{2-4}
& Retrained  & \textbf{0.0000} & \textbf{99.9978} \\ \cline{2-4}
& Unlearned  & 13.6200 & 99.9822 \\
\hline

\multirow{3}{*}{FLAME2}
& Trained    & 100.000 & 99.9479 \\ \cline{2-4}
& Retrained  &  \textbf{0.0000} & \textbf{100.0000} \\ \cline{2-4}
& Unlearned  & 12.9063 & \textbf{100.0000} \\
\hline

\end{tabular}
\end{table}

Table \ref{tab:experiments_jsd_class} presents the JSD results for the class unlearning experiments. For both datasets, the divergence between the trained and unlearned models is higher than the divergence between the retrained and unlearned models. These results align with the expected behavior, as unlearning should produce a model that is more similar to the retrained model than to the trained one. Although the divergence between the retrained and unlearned models remains relatively high, the unlearned model is closer to the retrained model than to the original, which differs from the sample unlearning evaluation. This difference may occur because, when forgetting an entire class, the model has no knowledge left about that specific class to be able to guide the output distribution of each data instance toward the correct classification.

\begin{table}[h!]
\setlength{\tabcolsep}{3pt}
\vspace{-0.2cm}
\caption{Class unlearning JSD results on CIFAR-10 and FLAME2.}
\label{tab:experiments_jsd_class}
\centering
\begin{tabular}{|c|c|c|c|}
  \hline
  Dataset & JSD (Trained, Unlearned) & JSD (Retrained, Unlearned) \\
  \hline
  CIFAR-10 & 0.9905 & 0.4552 \\
  \hline
  FLAME2 &  0.8572 & 0.1401 \\
  \hline
\end{tabular}
\end{table}

\section{Conclusions}
\label{sec:conclusions}
This paper studied the applicability of PGU, an unlearning approach designed for image classification tasks, to the context of AI-based aerial fire detection. Sample and class unlearning were evaluated with multiple metrics on the FLAME2 dataset and compared with a CIFAR-10 baseline.

The experimental results demonstrate that PGU is effective in both sample and class unlearning scenarios across the evaluated datasets. In the sample unlearning scenario, the unlearned model consistently achieved higher performance than the retrained models, while achieving a slightly slower RT on CIFAR-10 but being significantly faster on the FLAME2 dataset. Regarding the ASR results, they helped assess the effectiveness of unlearning, showing very low ASR values after the unlearning process. The FLAME2 ASR result, while somewhat higher than that of the retrained model, still represented a significant reduction relative to the original trained model, suggesting that the method effectively forgets the poisoned samples. However, the results for JSD in this scenario were not what was expected. The unlearned model remained closer in output distribution to the original trained model than to the retrained one. This may be explained by the fact that samples from the same classes as the forgotten instances remain in the training data, allowing the model to continue to generalize well and produce outputs similar to those of the original trained model.

In the class unlearning experiments, both the retrained and unlearned models experienced similar drops in overall performance after forgetting an entire class, with the effect more pronounced for FLAME2, likely due to its smaller number of classes. It is also important to note that in both CIFAR-10 and FLAME2, the retrained model was faster than unlearning, especially on FLAME2, where unlearning took twice the RT as retraining to forget the data. The forget and retain set accuracies confirmed that the unlearning process effectively preserves knowledge of the retained data, with both datasets showing high retain set accuracy. However, a residual forget set accuracy was observed, indicating that some traces of the forgotten class may persist in the unlearned model, not achieving full erasure as full retraining. In contrast to the sample unlearning experiments, the JSD results in the class unlearning setting aligned better with expectations. A possible explanation is that class unlearning requires removing all information associated with a specific class, resulting in a more significant change in the model's output distribution.

Overall, the results indicate that PGU can be effectively applied to fire detection datasets, demonstrating strong performance in both sample and class unlearning scenarios. The evaluated metrics successfully captured model utility, unlearning efficiency, and forgetting quality on the FLAME2 dataset. However, some metrics exhibited unexpected behavior in specific situations, such as the JSD results in the sample unlearning setting and the relatively high RT associated with class unlearning on FLAME2. In the future, it is important to explore how JSD behavior varies across different unlearning contexts and extend the evaluation of PGU to additional fire detection datasets to further validate this study's findings.

\section*{Acknowledgment}

This research was funded by the Itea Project NADIR (\# 22014) and Project NADIR (COMPETE2030-FEDER-01638900-19018) co-funded by Portugal 2030. Furthermore, this work also received funding from the project UID/00760/2025.

%
%

\bibliographystyle{splncs04}
\bibliography{refs}
\end{document}